\documentclass[letterpaper]{article} %
\usepackage{aaai25}  %
\usepackage{times}  %
\usepackage{helvet}  %
\usepackage{courier}  %
\usepackage[hyphens]{url}  %
\usepackage{graphicx} %
\usepackage{natbib}  %
\usepackage{caption} %
\usepackage{algorithm}
\usepackage{algorithmic}

\usepackage{newfloat}
\usepackage{listings}
\DeclareCaptionStyle{ruled}{labelfont=normalfont,labelsep=colon,strut=off} %
\floatstyle{ruled}
\newfloat{listing}{tb}{lst}{}
\floatname{listing}{Listing}

\usepackage{comment}
\usepackage{subfigure}

\usepackage{siunitx}
\usepackage{amsmath}
\usepackage{amssymb}
\usepackage{amsfonts}
\usepackage{amsthm}
\usepackage[capitalize,noabbrev]{cleveref}
\usepackage{booktabs}
\usepackage{newfloat}
\usepackage{listings}

\usepackage{enumitem} 
\newlist{researchq}{enumerate}{1}
\setlist[researchq]{%
  label=\textbf{RQ~\arabic*.},   %
  ref=RQ~\arabic*,      %
  leftmargin=*,         %
  itemsep=0.5ex,        %
  wide=0pt              %
}

\floatstyle{ruled}
\newfloat{listing}{tb}{lst}{}
\floatname{listing}{Listing}

\newcommand{\interleavedalgfull}{Preference Aligned Selection of Trees via Evolutionary Learning}
\newcommand{\interleavedalg}{PASTEL}

\newcommand{\maxiter}{T}
\newcommand{\iter}{t}

\newcommand{\rewardfunction}{r}

\newcommand{\policy}{\pi}

\newcommand{\node}{n}
\newcommand{\nodes}{N}

\newcommand{\treepolicy}{\hat{\policy}}

\DeclareMathOperator*{\argmin}{arg\,min}
\newcommand{\prefiter}{t}
\newcommand{\query}{Q}
\newcommand{\explanationset}{\hat{\Pi}}
\newcommand{\explanation}{\treepolicy}

\newcommand{\feedback}{o}
\newcommand{\featurevectordim}{d}
\newcommand{\utility}{u}

\newcommand{\recommendation}{{\explanation}}
\newcommand{\featurevector}{\mathbf{f}_{\hat{\pi}}}
\newcommand{\context}{\mathcal{E}}
\newcommand{\Feedback}{O}
\newcommand{\trueweight}{\boldsymbol{\theta}}
\newcommand{\featurize}{\phi}
\newcommand{\weight}{\boldsymbol{\hat{\theta}}}

\newcommand{\temperature}{\beta}

\newcommand{\maxdepths}{M}

\newcommand{\crossoverrate}{\rho}

\newcommand{\maxgen}{G}
\newcommand{\dataset}{\mathcal{D}}

\title{Aligning Agent Policies with Preferences: \\ Human-Centered Interpretable Reinforcement Learning}
\author{
    Stephanie Milani\textsuperscript{\rm 1}, %
    Zhicheng Zhang\textsuperscript{\rm 1}, Nicholay Topin\textsuperscript{\rm 2}, Lirong Xia\textsuperscript{\rm 3}, Fei Fang\textsuperscript{\rm 1}
}
\affiliations{
    \textsuperscript{\rm 1}Carnegie Mellon University, 5000 Forbes Ave, Pittsburgh, PA 15213 USA\\
    \textsuperscript{\rm 2}Matchmatch, 251 Little Falls Drive, Wilmington, DE 19808 USA\\
    \textsuperscript{\rm 3}DIMACS and Rutgers University, 57 US Highway 1, New Brunswick, NJ 08901 USA\\ 
    smilani@cs.cmu.edu, 
    zczhang@cmu.edu, nicholay.topin@gmail.com, 
    lirong.xia@rutgers.edu,
    feifang@cmu.edu
}

\copyrighttext{Copyright \copyright\space 2025, Association for the Advancement of Artificial Intelligence (www.aaai.org). All rights reserved. Author's version of a paper published in \emph{Proceedings of the Eighth AAAI/ACM Conference on AI, Ethics, and Society (AIES 2025)}, pp.~1711--1723. Version of record: \url{https://doi.org/10.1609/aies.v8i2.36668}.}
\begin{document}

\maketitle

\begin{abstract}
An unaddressed challenge in interpretable reinforcement learning (RL) is to enable AI agents to integrate preference feedback into the policy generation process. 
Existing methods collect feedback only after training is complete, neglecting opportunities to \textit{inform} the learning process.
To address this gap, we propose a novel framework to align interpretable policies with human feedback during training.
Our framework interleaves preference learning with an evolutionary algorithm, using updated preference estimates to guide the generation of better-aligned policies, and using newly-generated policies to query users to refine the preference model.
Evolutionary algorithms enable the exploration of the full space of policies; however, it is intractable to maintain separate preference estimates---like win rates or utility values---for each individual policy in this infinite space.
To handle this challenge, we propose to represent policies as feature vectors consisting of a finite set of meaningful attributes.
For example, among a set of policies with similar performance, some may be more intuitive or more amenable to human intervention.
To maximize the value of each user query, we employ a novel filtering technique to avoid presenting policies that are dominated in all dimensions, as repeated selections of clearly superior policies provides little information. 
We validate our method with experiments on synthetic preference data on two RL environments. 
We show that it produces RL policies that are not only better-aligned with user preferences but also more efficient in the number of user queries.
\end{abstract}

\section{Introduction}
\label{sec:intro}
AI agents are increasingly developed for high-stakes decision-making, like finance~\citep{xiao2024tradingagents} and education~\citep{zhang2024simulating}. 
In these settings, AI agents will make or recommend a sequence of actions toward some overarching goal.
These decisions are captured by a policy, which defines the agent's behavior across situations and contexts. 
A natural choice for training these policies is reinforcement learning (RL)~\citep{sutton2018reinforcement}, as it provides a principled framework to enable agents to optimize long-term objectives through trial and error.
Achieving strong performance in complex settings typically requires representing policies with expressive function approximators~\citep{mnih2013playing,carroll2022uni}. %

While effective, these representations are often opaque, hindering our ability to understand and collaborate with these agents~\citep{kenny2023towards}. 
Moreover, more widespread AI deployment means actions can impact human well-being at scale.
In these contexts, regulatory and ethical frameworks~\cite{ai2023artificial} increasingly demand that AI agents be not only performant but also understandable and subject to meaningful human oversight.
Interpretable models---such as decision trees (DTs)~\citep{mccallum1996reinforcement,pyeatt2001decision,gupta2015policy} or rule lists---are frequently proposed as a way to meet these expectations by exposing the internal structure of the agent’s policy.
The key advantage of these structures is that they expose the reasoning process itself, in a way that is faithful to the true decision-making process of the agent. 

However, interpretability is itself nebulous and context-specific. 
In practice, many desirable properties emerge from the overall structure of a policy, not from its individual components. 
Among a set of interpretable policies with similar performance, some may better support fairness, be easier to audit by being more concise, or offer clearer hooks for human intervention. 
At the same time, some of these properties are emergent characteristics of a whole policy, and policy subcomponents cannot be evaluated for these properties in isolation.
For example, a limit on the number of nodes used by a policy cannot be factored into equivalent local limits. 
Likewise, fairness is generally measured in expectation, across all paths.

\begin{figure}[tp]
    \centering
    \includegraphics[width = 0.99\columnwidth]{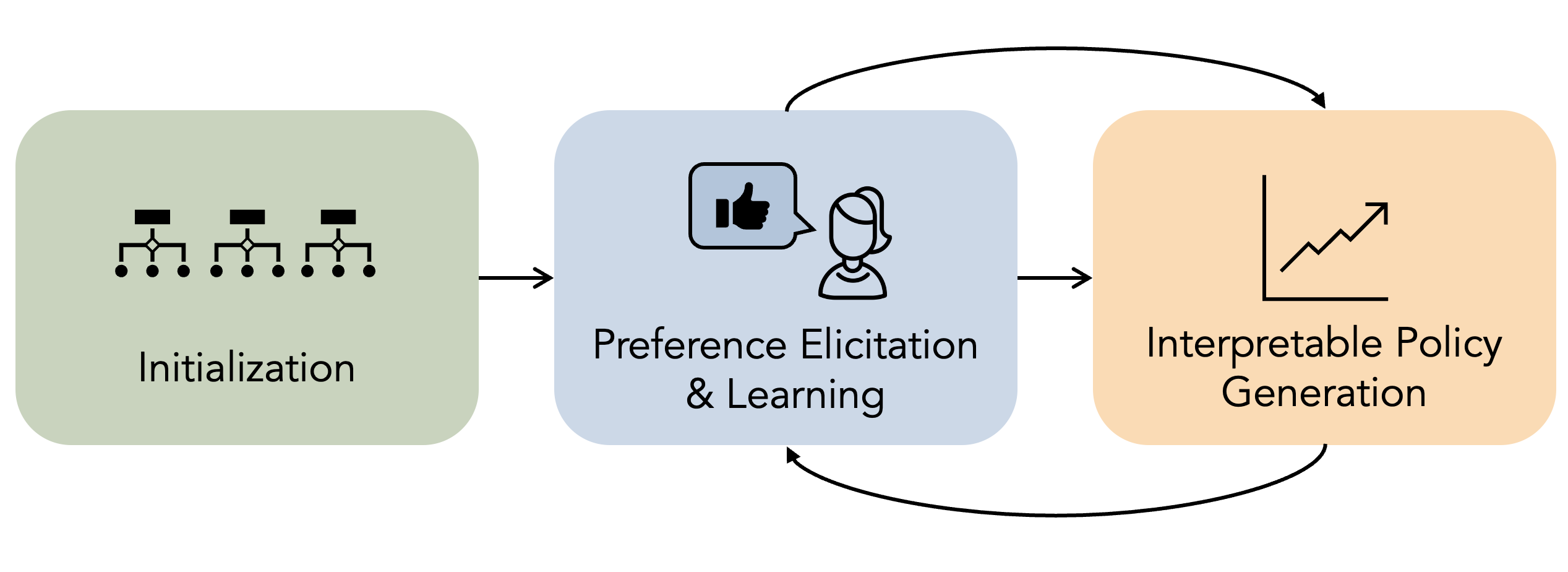}
    \caption{{Overview of \interleavedalg{},} 
    a novel algorithm for interpretable RL consisting of two main parts: i) preference elicitation and learning and ii) interpretable policy generation. 
    In i), users provide feedback on interpretable models.
    During ii), the current preference estimate guides generation of models that better align with user preferences.
    }
    \label{fig:test}
\end{figure}

Standard RL approaches excel at incrementally improving local portions of a policy, but these approaches cannot account for preferences about an entire policy. 
To address this limitation, we introduce a framework that learns user preferences across high-level attributes and selects a policy that maximally fits these preferences.
These attributes reflect key desiderata for these policies, which can be established from both regulatory guidance (e.g., the EU AI Act~\citep{act2024eu}) and human-centered design (e.g., the ease of tracing decisions for oversight and the clarity of policy outputs). 
This representation allows us to define user or institutional preferences as utility functions over the policy space, enabling explicit reasoning about tradeoffs and alignment. 
This compact representation also enables the direct usage of human feedback during \textit{training} or test-time adaptation to develop better-aligned policies. %

\newpage
In this work, we propose a novel learning approach to support developing preference-aligned interpretable agents.
Our approach, shown at a high level in~\Cref{fig:test}, explicitly learns underlying user preferences, and our policy generation step selects for policies that better fit user preferences.
This in-the-loop policy training enables simultaneous refinement of preference estimates and the generation of new policies to align with those estimates. 
In both cases, our method centers on a shared insight: representing policies as feature vectors over deployment-relevant attributes enables the modeling of preferences over the space of policies, not just their outputs.
This idea also enables us to construct an \emph{interpretable} latent representation of the user preference, such that an end user or decision maker could audit, inspect, and reason about it.

\paragraph{Contributions.} We make the following contributions.
We propose \emph{\interleavedalgfull{}} (\interleavedalg), the first algorithm to leverage preference feedback for interpretable RL training. 
This algorithm consists of three main parts.
First, we introduce a simple but effective evolutionary algorithm (EA) to guide training toward DT policies that are better tailored to user preferences. 
Second, we maintain a population of preference estimates to more informatively select the policies for eliciting user feedback. 
Third, we improve efficiency by pruning the set of candidate DT policies for querying by maintaining the Pareto frontier.
Through experiments on two RL environments using synthetic but empirically justified preference data, we show that PASTEL yields policies that are better aligned with user preferences and is more sample efficient in the number of user queries, decreasing the burden on human users.
By bridging the gap between training RL agents and evaluating their explanations, we believe our work opens new avenues for developing more interpretable, user-centered RL systems.
In summary, we contribute:
\begin{itemize}
    \item The first formal framework for preference-based interpretable RL, 
    \item \interleavedalg{}, the first algorithm to leverage preference feedback to train interpretable RL policies, and
    \item An empirical evaluation that demonstrates \interleavedalg{} produces more preference-aligned policies compared with standard techniques.
\end{itemize}

\section{Background}

\paragraph{Reinforcement Learning.}
RL is a framework in which an agent learns to make decisions through interacting with an environment~\citep{sutton2018reinforcement}.
An RL problem is typically modeled as a Markov decision process~\citep{puterman2014markov}, which is a tuple $(\mathcal{S}, \mathcal{A}, T, \rewardfunction, \gamma)$.
Here, $\mathcal{S}$ is the state space, $\mathcal{A}$ is the action space, $T$ is the transition probability function, %
$\rewardfunction$ is the reward function, and $\gamma$ is the discount factor.
The agent aims to find a policy $\pi: \mathcal{S} \rightarrow \mathcal{A}$ that maximizes the expected cumulative discounted reward.
To maximize performance, policies often take the form of neural networks~\citep{schulman2017proximal}.

\paragraph{Interpretable Policies.}
There exist various interpretable alternatives to neural networks, such as domain-specific programming languages~\citep{verma2018programmatically}, human-friendly prototypes~\citep{kenny2022towards}, and simple symbolic rules~\citep{ma2021learning}.
We focus on DT policies~\citep{lipton2018mythos,rudin2019stop}, which are widely used to model or explain policies in RL~\citep{pyeatt2001decision,milani2023maviper,chen2024rgmdt,tambwekar2024towards}.

\paragraph{Preference Elicitation.}
Pairwise comparisons are a common supervision signal in preference elicitation~\citep{chen2013pairwise,bengs2021preference}. 
Rather than assigning absolute scores to items~\citep{lai1985asymptotically}, users compare two alternatives $i$ and $j$, expressing a preference $i \succ j$ if item $i$ is preferred. 
The Bradley--Terry model~\citep{bradley1952rank} assigns each item $i$ a latent utility score $\utility_i \in \mathbb{R}$, and models the probability of a pairwise preference as:
\begin{equation}
\mathbb{P}[i \succ j] = \frac{\exp(\utility_i)}{\exp(
\utility_i) + \exp(\utility_j)}.
\label{eq:bt_model}
\end{equation}
This formulation captures stochasticity in human preferences while remaining simple to estimate via maximum likelihood, as we will later see. 
Pairwise comparisons are also widely used in practice, particularly for applications where absolute utility is hard to elicit but relative judgments are easier and/or more reliable~\citep{carterette2011system,pelanek2016applications,ouyang2022training}.

\section{Problem Statement}
\label{sec:problem_statement}
We first formulate the problem of incorporating user feedback into interpretable RL to identify the most preferred policy. 
We propose to model the problem as an online, iterative process in which a learner interacts with a user by eliciting pairwise comparisons between candidate policies. 
To capture practical constraints on the amount of feedback, the interaction proceeds over a fixed query budget, $\maxiter$.

\paragraph{Preference Elicitation Framework.}
At each iteration $\prefiter \in [\maxiter]$, the learner queries the user to obtain additional preference information. 
Standard bandit settings assume precise numerical reward specification; however, users may struggle to articulate this feedback, as it requires communicating exact values and tradeoffs. %
To address this issue, pairwise comparisons have emerged as a popular supervision signal~\cite{bengs2021preference,carterette2011system,chen2013pairwise,christiano2017deep,ouyang2022training}. 
Rather than assigning absolute scores~\cite{lai1985asymptotically}, users compare two alternatives $i$ and $j$, expressing a preference $i \succ j$ if item $i$ is preferred. 
We adopt this form of feedback in our work.
Specifically, the learner presents the user with a pair of policies $\query_\prefiter= (\hat{\pi}_\prefiter^i, \hat{\pi}_\prefiter^j)$ from a set $\hat{\Pi}_\prefiter$. 
The user gives stochastic feedback $\Feedback_\prefiter  \in \{0,1\}$, realized as $\feedback_\prefiter$, with the probability of selection determined by their utility function $\utility$.

\paragraph{Preference Feedback Model.}
Human preferences are often context-dependent and noisy~\cite{kahneman2021noise,otto2022context}. 
Rather than assuming users always choose the utility-maximizing option, we adopt a stochastic response model. 
We follow the standard Bradley-Terry model~\cite{bradley1952rank,luce2012individual} (\Cref{eq:bt_model}) with a rationality coefficient~\cite{laidlaw2022boltzmann,shah2016estimation}.
Specifically, a user's stochastic response $\feedback$ to queries $\query = (\hat{\pi}^i, \hat{\pi}^j)$ is based on their underlying linear utility function $\utility$~\cite{chu2011contextual,li2010contextual,saha2021optimal}.
Given two policies $\hat{\pi}^i, \hat{\pi}^j$ %
the probability that $\hat{\pi}^i$ is preferred to $\hat{\pi}^j$ is:
\begin{align}
\mathbb{P}(\explanation^i \succ \explanation^j | \trueweight) = \frac{1}{1 + \exp \bigg(\temperature \Big(\utility \left({\hat{\pi}^j}; \trueweight \right) - \utility \left( {\hat{\pi}^i} ;
 \trueweight \right)\Big)\bigg)},
\label{eq:boltzmann_rational_pairwise}
\end{align}
where $\temperature$ is an inverse temperature parameter governing the stochasticity of user responses and $\trueweight \in \mathbb{R}^\featurevectordim$ is a latent parameter vector representing user preferences.

\paragraph{Learning Objective.}
The learner aims to identify a high-utility policy using a bounded number of queries $\maxiter$. 
After $\maxiter$ queries, the learner outputs a recommended policy $\recommendation_\maxiter$. 
We define the objective as selecting a policy to maximize the user’s true utility:
\begin{equation}
\max_{\explanation \in \explanationset} \utility(\explanation; \trueweight), 
\label{eq:learner_objective}
\end{equation}
where $\explanationset$ is the set of candidate policies. Since $\utility(\cdot; \trueweight)$ is not directly observable, the learner must infer which policy to recommend based only on the observed comparisons.

\begin{algorithm}[tb]
\caption{\interleavedalg}
\begin{algorithmic}[1]
\STATE $\{\weight^i_0\}_{i=1}^N \gets \textsc{InitializeEstimates}()$ \label{alg:init}
\STATE $\pi^* \gets$ \textsc{TrainRLExpert}(){}
\STATE $\Pi_0 \gets$ \textsc{GenerateInitialPopulation}({$\pi^*$})
\STATE $\mathbf{f} \gets \{\featurize(\hat{\pi}, \context) \mid \hat{\pi} \in \Pi_0\}$
\FOR{$t = 1$, \dots, $T$}
    \STATE $\Pi_{t-1} \gets$ \textsc{ParetoFilter}($\Pi_{t-1}$)
    \STATE $Q_{t-1} \gets$ \textsc{SelectQuery}({$\Pi_{t-1}, \{\weight^{i}_{t-1}\}_{i=1}^N$})
    \STATE $o_{t-1} \gets$ \textsc{QueryUser}({$Q_{t-1}$})
    \STATE $\{\weight^i_t\}_{i=1}^N \gets \textsc{Update}(\{\weight^{i}_{t-1}\}_{i=1}^N, Q_{t-1}, o_{t-1})$

    \FOR{each $\weight_t^i$}
        \STATE $\Pi^i_t \gets$ \textsc{RunEvolutionaryAlgorithm}({$\weight_t^i, \Pi_0$}) 
    \ENDFOR

    \STATE $\Pi_t \gets$ \textsc{AggregatePopulations}($\{\Pi_t^i\}_{i=1}^N$)
\ENDFOR
\STATE {Calculate utility $\hat{\utility}_T$ under each $\weight_T$}
\STATE \textbf{return} $\hat{\pi}^* \gets \arg\max_{\pi \in \Pi_T} \hat{\utility}_T(\pi)$

\end{algorithmic}
\label{alg:interleaved_algorithm}
\end{algorithm}

\section{\interleavedalg{}}
Equipped with our problem formulation, we now ask: how can we find interpretable policies that align with what people actually want? 
In nearly all existing preference learning settings, generating entirely new items (e.g., new movies or products) is infeasible, so the learner focuses on ranking existing options. 
In contrast, our setting allows for the generation of new policies during interaction.

Leveraging this insight, we propose \interleavedalg, an algorithm that interleaves preference learning and policy generation. 
In each iteration $\prefiter \in [\maxiter]$, the algorithm updates its estimate of the user’s preferences based on pairwise comparisons, then uses this estimate to guide the generation of new interpretable policies. 
Because the flexibility of policy generation poses the challenge of efficiently searching what is effectively an infinite set, PASTEL 
estimates user preferences over a compact space rather than tracking performance for each policy individually.
We detail \interleavedalg{} in~\Cref{alg:interleaved_algorithm}.

\subsection{Preference Modeling Over Interpretable Policies}
The space of candidate policies is often large but reducible to a set of important factors. 
For example, two DTs might achieve similar performance but have different depths. 
Evaluating and estimating utility for each policy independently ignores these shared attributes. 
As a result, we propose to share information \textit{across} policies by representing each policy with a feature vector that encodes key attributes. 
Now, we learn a preference model over \emph{features} rather than discrete policies. 
This approach supports transparent reasoning about preferences.
For example, if a loan approval policy has features for approval rate and fairness with learned weights $\weight=[0.3, 0.8]$, respectively, then the company prioritizes fairness over maximizing approvals.
We now explain how we transform the policies and utility model to accommodate this new featurization.

\paragraph{Featurize Policy.} Let $\hat{\Pi}$ denote the set of all possible policies of a specific form and $\context$ represent the set of all possible environmental or contextual information.
Let $\featurize: \hat{\Pi} \times \context \rightarrow \mathbb{R}^\featurevectordim$ be a function that encodes a policy $\hat{\pi}$ and the environment information into a $\featurevectordim$-dimensional feature vector $\featurevector \in \mathbb{R}^\featurevectordim$.
Because users evaluate policies by examining observable properties, like the structure, we assume that $\featurize(\cdot)$ captures all aspects of the policy that contribute to the user preference evaluation.
In other words, we assume that the mapping is known and sufficient to describe preferences, such that,
\begin{equation}
\featurevector = \featurize(\hat{\pi}, \context). %
\label{eq:feature_vector_extraction}
\end{equation}
These features must be well-defined computations and may include structural attributes of the policy, performance metrics, and explanation characteristics.

\paragraph{Reparameterize Utility Model. } 
We now handle the user's utility function. 
Observe that, given $\featurevector$ and $\weight$, we can preserve the original linearity assumption by simply rewriting $\utility(\hat{\pi}; \weight)$ as a linear combination of the policy features: 
\begin{equation}
\utility(\hat{\pi}; \trueweight) = \utility(\featurize(\hat{\pi}, \context); \trueweight) = \featurevector^\top\weight.
\label{eq:utility}
\end{equation}
An appropriate choice of $\featurize(\cdot)$ can capture potentially non-linear and non-differentiable preferences over policies.
Then, we derive the recommendation as: 
\begin{equation}
\recommendation_\maxiter = \text{argmax}_{\explanation \in \explanationset}\hat{\utility}_\prefiter(\explanation; \weight_\maxiter),
\label{eq:highest_utility_explanation}
\end{equation}
where $\hat{\utility}$ is the current utility estimate based on the estimated preference vector $\weight_\maxiter$ at iteration $\maxiter$ and $\explanationset_\maxiter$ is the set of policies considered up to iteration $\maxiter$.

\subsection{Preference Elicitation and Learning}
Equipped with the ability to handle potentially infinite policies with our choice of representation, we now introduce our preference elicitation and learning process. 
Our approach combines a novel selection strategy to navigate the space of preferences with an update mechanism to move the preference estimates closer to the ground-truth preference. 
With our approach, we aim to converge on accurate preference estimates while handling stochasticity.

\paragraph{Maintain Ensemble of Preference Estimates.}
Inspired by the Query by Committee paradigm in active learning~\cite{seung1992query}, we initialize a diverse ensemble of guesses $\{\weight^{i}_{t-1}\}_{i=1}^N$ about the true user preference to promote exploration (\Cref{alg:interleaved_algorithm}, line~\ref{alg:init}).
Each $\weight$ can be thought of as a hypothesis about the user preference. 
Accompanying each estimate is an EA, such that the output of the EA maximizes the current guess.
During the policy selection step, each estimate $\weight^i$ contributes equally to the decision through a voting mechanism, %
breaking ties uniformly at random (\Cref{alg:interleaved_algorithm}, line 16).
Because these estimates are trained on the same data, they should eventually converge to similar policies.
The idea is to use these estimates to not only evaluate the quality of the current policies but also guide the generation of new policies, as we will later discuss.

\paragraph{Filter Data by the Pareto Frontier.}
Given that users have limited time, we want each query to be informative.
Consequently, we avoid presenting policies that are dominated in all dimensions, as repeated selections of clearly superior policies provide little information about how users trade off different feature dimensions. 
Instead, we propose filtering the policy set based on the Pareto frontier (\Cref{alg:interleaved_algorithm}, line 6).
Given a dataset $D$ in a multi-dimensional space and a corresponding preference direction for each dimension, we identify the points that comprise the Pareto frontier:
\begin{equation}
\mathcal{P} = \{x \in D \mid \nexists y \in D, \text{ such that } y \text{ dominates } x\},
\end{equation}
where a point $y$ dominates $x$ if it is at least as good in all dimensions and strictly better in at least one dimension.
\interleavedalg{} then chooses from this reduced set for preference elicitation.
In many practical cases, the size of the Pareto frontier grows sublinearly with respect to $n$. For instance, in two-dimensional problems, it follows a logarithmic relationship~\citep{bentley1978average}. 
Filtering reduces the complexity from $O(\maxiter n^2)$ to $O(\maxiter \log^2n)$, so we can explore the use of more computationally intensive techniques for identifying the most informative pairs for comparison.

\paragraph{Select Queries for Feedback Using Uncertainty. } We introduce a novel approach to identify the most informative query, a pair of items $(\mathbf{f}_{\hat{\pi}_j}, \mathbf{f}_{\hat{\pi}_k})$ from a set $F$, given $\{\weight^i\}_{i=1}^N$. 
We seek to identify the most uncertain examples over the entire ensemble. 
Specifically, we compute hypothetical gradient updates for both possible outcomes for each parameter.
As a result, for each potential pair and each $\weight_i$, the algorithm computes two hypothetical updates: 
\begin{align*}
    \weight_i^{(j)} &= \weight_i - \eta \nabla \mathcal{L}(\mathbf{f}_{\hat{\pi}_j} \succ \mathbf{f}_{\hat{\pi}_k}| \weight_i) \mathrm{\,\,\, and \,\,\,} 
    \\ \weight_i^{(k)} &= \weight_i - \eta \nabla \mathcal{L}(\mathbf{f}_{\hat{\pi}_k} \succ \mathbf{f}_{\hat{\pi}_j} | \weight_i),
\end{align*} where $\eta$ is the learning rate and $\nabla \mathcal{L}$ is the gradient of the logistic loss. 
We then compute the cosine similarity $\cos(\weight_j^{(i)}, \weight_j^{(k)})$ for each $\weight_j$ to measure the degree of alignment in the parameter space. 
Low cosine similarity means the two potential updates point in opposite directions, indicating more uncertainty about the outcome.
Consequently, the algorithm selects the pair $(\mathbf{f}_{\hat{\pi}_j}, \mathbf{f}_{\hat{\pi}_k})$ that minimizes the average cosine similarity across all $\weight_i$:
\begin{equation}
    (\mathbf{f}_{\hat{\pi}_j}, \mathbf{f}_{\hat{\pi}_k}) = \argmin_{(\mathbf{f}_{\hat{\pi}_j}, \mathbf{f}_{\hat{\pi}_k})} \frac{1}{m} \sum_{i=1}^m \cos(\weight_i^{(j)}, \weight_i^{(k)}).
    \label{eq:selection_process}
\end{equation}

\paragraph{Preference Update.} 
To learn preferences, \interleavedalg{} must query users, then leverage that feedback to update preference estimates. 
To update the estimates, we adopt a logistic regression model with stochastic gradient updates. 
After receiving (noisy) feedback $\feedback_\iter$ about $Q_\iter$ from the user based on~\Cref{eq:boltzmann_rational_pairwise},
\interleavedalg{} updates each \( \weight \) as: 
\begin{equation}
\weight_{\iter+1} = \weight_\iter + \alpha \cdot \bigg(\feedback_\iter - \sigma \Big(\weight_\iter^\top (\featurevector - \featurevector')\Big)\bigg) \cdot (\featurevector - \featurevector'),
\label{eq:preference_update}
\end{equation}
where $\alpha$ is the learning rate, $\sigma(\cdot)$ is the logistic function, $\feedback_\iter \in \{0, 1\}$ is the binary label derived from the user's feedback, and $\featurevector - \featurevector'$ is the difference between the feature vectors (\Cref{alg:interleaved_algorithm}, line 9).

\subsection{Interpretable Policy Generation} \label{sec:evolution}
We now focus on generating new structures to align with those preferences.
The goal is to create these structures such that they can be checked against (and possibly added to) the current Pareto frontier for further preference elicitation. 
Because many popular structures used in interpretable RL, such as DTs, are not differentiable, we require an algorithm that does not rely on gradients.\footnote{When the interpretable models or explanations can be updated using gradients, one can directly leverage work that uses preference feedback for RL~\citep{christiano2017deep,bai2022training}.} 
As a result, we introduce a novel module that leverages the power of evolutionary algorithms (EAs) to generate new DT policies.
EAs~\citep{back1993overview} do not require the objective function to be differentiable. 
They work by evolving a population of solutions over generations to optimize a given objective function, called the fitness function.  
It is called in~\Cref{alg:interleaved_algorithm}, line 11, and additional details are in~\Cref{fn:ea}. 

\begin{algorithm}[t]
\caption{\textsc{RunEvolutionaryAlgorithm}}
\begin{algorithmic}[1]
\STATE \textbf{Input:} Preference vector $\weight_t^i$, initial population $\Pi_0$, crossover rate $\rho$
\STATE \textbf{Output:} New population $\Pi_t^i$
\FOR{$g = 0$, \dots, $\maxgen - 1$}
    \STATE Evaluate fitness of each policy in $\Pi_g$ using $\mathbf{f}_{\hat{\pi}}^\top \weight_t^i$ \label{line:fitness}
    \STATE Initialize next population $\Pi^i_{g+1} \gets \emptyset$
        \WHILE{$|\Pi^i_{g+1}| < |\Pi^i_{g}|$}
            \STATE $(p_1, \mathbf{f}_{p_1}), (p_2, \mathbf{f}_{p_2}) \leftarrow$ \text{SelectParents}($\Pi^i_g$)
            \STATE Generate a random number $a \in [0,1]$
            \IF{$a < \crossoverrate$}
                \STATE $p_1, p_2 \leftarrow$ \text{Crossover}($p_1, p_2$)
            \ENDIF
            \STATE \text{Mutate}($p_1$), \text{Mutate}($p_2$)
            \STATE $\mathbf{f}_{p_1}, \mathbf{f}_{p_2} \gets$ \textsc{ExtractFeatureVectors}({$p_1$, $p_2$})
            \STATE Add $(p_1, \mathbf{f}_{p_1}),  (\mathbf{f}_{p_2}, p_2)$ to $\Pi^i_{g+1}$
        \ENDWHILE
\ENDFOR
\STATE \textbf{return} $\Pi_t^i = \Pi_{\maxgen}$
\end{algorithmic}
\label{fn:ea}
\end{algorithm}

\paragraph{Generate Policies with EA. }
In \interleavedalg{}, we call the EA for each $\{\weight^i_t\}_{i=1}^N$, such that the fitness function for the associated EA evaluates the quality of each individual in the population with $\weight^i$. 
Intuitively, this means that each EA aims to find solutions that maximize the current preference estimate.
Each EA runs for $\maxgen$ generations to iteratively modify the policy population.
Within a generation $g$, each policy $\treepolicy \in \Pi_g$ is scored by the utility $\featurevector^\top \weight_\prefiter^{i}$ (\Cref{fn:ea}, line \ref{line:fitness}).
The next population $\Pi_{g+1}$ is first formed by tournament \emph{selection}, retaining parents with probability proportional to fitness. 
Specifically, $P$ random individuals from the population compete based on their fitness, and the best among them is chosen as a parent. 
Then, new policies are formed using \emph{crossover} (recombining selected pairs to exploit complementary structure) and \emph{mutation} (randomly perturbing offspring to sustain diversity). 
These mechanisms can be thought of as balancing exploitation of known high-quality policies with exploration of promising regions of the policy space.
The procedure then outputs $\Pi_\prefiter^{i} = \Pi_{\maxgen}$, from which the highest-fitness policy can be extracted.
The new policy is compared with the set of policies in the Pareto frontier and added to the set if it is non-dominated.
The idea is to iteratively add more candidate policies to this set as our estimates of the user preferences improve given more user feedback.

\paragraph{Create New Policies with Mutation and Crossover. } We now specify the two main processes for creating new policies: crossover and mutation.
For crossover, we introduce a procedure called subtree swapping. 
Once two DTs have been selected for crossover, 
subtree swapping first randomly selects a node within the tree structure of the two parents, denoted as $\node_{\text{cross}} \in \nodes$.
Then, the subtrees rooted at this node are exchanged, resulting in two new individuals.
Mutation occurs over randomly-selected nodes in one of three ways, determined by tunable weights: random, subtree rebuilding, and subtree removal.
Random mutation ($\mathcal{M}_{\text{rand}}$) selects a random feature and a corresponding split value (or selects a new random action) to create a new node $\node'$. 
Subtree rebuilding ($\mathcal{M}_{\text{subtree}}$) first retrieves the subset of data $\dataset_{\text{path}} \in \dataset$ corresponding to a chosen node.
The subtree is then reconstructed using imitation learning with $\dataset_{\text{path}}$. 
Subtree removal replaces the subtree rooted at the selected node with an action.

\paragraph{Expedite Run-Time.}
Because we envision this system running in real-time with real users providing preference feedback, we introduce a method to speed up one of the more computationally-expensive parts of our method: estimating the reward of a policy during feature extraction (\Cref{fn:ea}, line 13).
With a large number of candidate policies to precisely evaluate at each round of the EA, this estimation step quickly becomes burdensome.
As a result, we use a UCB-inspired bound~\citep{slivkins2019introduction} to adaptively pick policies for roll-out.

\begin{table*}[t]
    \centering
    \begin{tabular}{p{0.13\textwidth}p{0.13\textwidth}p{0.14\textwidth}||p{0.13\textwidth}p{0.13\textwidth}p{0.14\textwidth}}
    \toprule
    \multicolumn{3}{c||}{\textbf{CartPole-v1}} & \multicolumn{3}{c}{\textbf{PotholeWorld-v0}} \\
    \hline
    Feature & Type & Values & Feature & Type & Values \\
    \hline
    Reward & Performance & $[0,500]$ & Reward & Performance & $[-170,49.95]$ \\
    Depth & Structural & $\{0, \dots, 10\}$ & Depth & Structural & $\{0, \dots, 10\}$ \\
    Num. leaves & Structural & $\{1, \dots, 1024\}$ & Num. leaves & Structural & $\{1, \dots, 1024\}$ \\
    Feature used & Explanation & $\{0, 1\}$& Action taken & Explanation & $\{0, 1\}$ \\
    \bottomrule
    \end{tabular}
    \caption{{Features used in the preference vectors for the two environments.} 
    Each environment incudes performance, structural, and explanation-based attributes to highlight the diversity of attributes that can be accommodated by our method.
    Here, ``Feature used'' corresponds to the inclusion of a specific feature in the state space as a feature that is tested in the internal node of the DT. }
    \label{tab:features_used}
\end{table*}

\section{Experimental Setup}
\label{sec:setup}

We evaluate the performance of \interleavedalg{} on two different RL environments. 
Because DTs are generally considered interpretable, we conduct a \textit{functionally-grounded} evaluation~\citep{doshi2017towards}, in which we define a specific set of features that would inform user preferences for interpretable models and simulate these preferences.
A crucial advantage of simulated environments is we can evaluate how well our model is able to recover the preferences of the ``ground truth'' users, which provides insights about how our methods could perform with real users. 
We seek to answer the following questions:
\begin{researchq}
    \item Preference Alignment: Does \interleavedalg{} produce more preference-aligned trees? Does it do so in a query-efficient manner?
    \item Human-AI Interaction: What benefits does \interleavedalg{} have in terms of user interactions?
    \item Noise Robustness: How robust is \interleavedalg{} to preference noise?
    \item Ablation Study: Which components of \interleavedalg{} contribute most to its performance?
\end{researchq}

\paragraph{Environments.}
We select CartPole-v1 and PotholeWorld-v0 as our test environments because a reward-optimal policy can be represented as a DT. 
CartPole-v1, a classic control problem, offers a domain with a low-dimensional state space (cart position, velocity, pole angle, and angular velocity) and binary actions (push left or right). 
In contrast, PotholeWorld-v0~\citep{topin2021custard} presents a more complex, driving-inspired scenario where an agent navigates lanes to avoid obstacles. 
We augment PotholeWorld-v0 with a controllable parameter governing lane reward trade-offs. 
The state is the current position, with three possible actions corresponding to lane choices. 
As a result, the agent must learn through experience to navigate around the potholes.

\paragraph{Features.} 
For our feature vectors (computed as in~\Cref{eq:feature_vector_extraction}), we test with $d=4$ features for each environment. 
\Cref{tab:features_used} shows the features used.

\paragraph{Preference Generation.} To generate the values for the user preference $\trueweight$, we use a vector scaling technique~\cite{ehrgott2005multicriteria}.
Specifically, we linearly combine the basis vectors, with each vector maximizing only one preference.
This setup enables the exploration of explicit trade-offs among these preferences by adjusting the scaling factor for each vector entry $\alpha$, such that $\sum_{i=1}^{\featurevectordim} |\trueweight_i| = 1$.
The scaling factor is 0.25, resulting in 35 different $\trueweight$ values per environment.
We run each $\trueweight$ with 3 random seeds for each experiment.

\paragraph{Baselines. } We compare with two baselines: VIPER~\citep{bastani2018verifiable} and Randomized Dueling Preference Selection (RDPS).
VIPER is an interactive imitation learning algorithm in which an expert policy $\pi^*$ provides corrections to a DT student. 
It does not incorporate preferences in its learning process, so the best DT policy is chosen based on reward only.
The RDPS baseline is inspired by randomized dueling bandit algorithms used in preference-based learning. 
The algorithm maintains the current best policy.
At each iteration $t$, the algorithm compares the current best with a randomly selected challenger.
After eliciting pairwise preference feedback, the winner of the duel becomes the updated best explanation. 
This process is repeated for $T$ queries.
Note that this algorithm does not attempt to estimate the ground-truth preference model, which could make it more susceptible to preference noise.

\paragraph{Policy Set Initialization. } To create the initial policy population, %
we use a modified version of VIPER~\cite{bastani2018verifiable}.
Specifically, to obtain a broader variety of tree policies, we introduce a depth randomization procedure (in which we choose a set of $\maxdepths$ maximum depths and call the VIPER algorithm under the maximum depth constraint). 
Rather than initializing the population only with the single best DT, we use all DTs generated over all iterations. 

\paragraph{Performance Metrics.}
Our goal is to generate agent policies that align with preferences. 
Our main performance metric is the \textit{alignment} score, which we compute using $\hat{\utility}\iter(\explanation; \trueweight)$.
We normalize the alignment score using the practical maximum and minimum possible alignment scores of a policy of that structure.
We obtain these values by running the EA for each $\trueweight$ and its inverse, $-\trueweight$, respectively. 
The normalized values are in $[0,1]$.

\section{Results}
\label{sec:results}

\begin{figure}[t]
    \centering
        \includegraphics[width=.99\columnwidth]{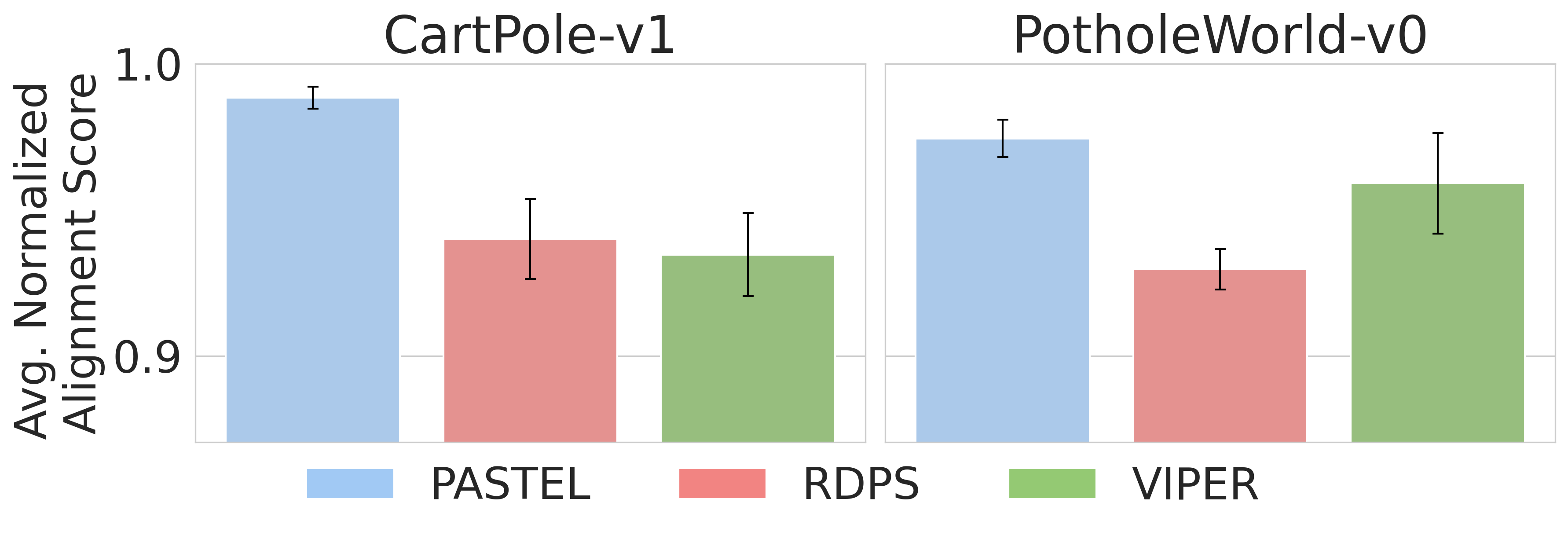}
    \caption{{Comparison of normalized alignment scores.}
    Error bars correspond to standard error.
    By explicitly incorporating preferences over policies and using those preferences to generate new policies, \interleavedalg{} creates more aligned interpretable policies than the baselines in both environments.
}
\label{fig:preference_scores}
\end{figure}
\subsection{RQ 1: Preference Alignment}
To evaluate whether \interleavedalg{} produces better-aligned DT policies, we first examine performance under an \textit{easy} noisy regime by setting $\beta = 10$ in~\Cref{eq:boltzmann_rational_pairwise}. 
We assess policy alignment quality at the maximum training horizon $T$ ($T=40$ for PotholeWorld-v0 and $T=20$ for Cartpole-v1) then examine sample efficiency across various values of $T$.
We then analyze the ability of \interleavedalg{} to recover the underlying user preference.

\paragraph{\interleavedalg{} produces better aligned policies.} 
After a predetermined number of $T$ queries, \interleavedalg{} produces substantially more preference-aligned trees than both VIPER and RDPS in both environments.
As shown in~\Cref{fig:preference_scores}, this result indicates that personalizing policies to support end users in their goals and to align with their preferences is possible.

\begin{figure}[t]
    \centering
    \includegraphics[width=.92\columnwidth]{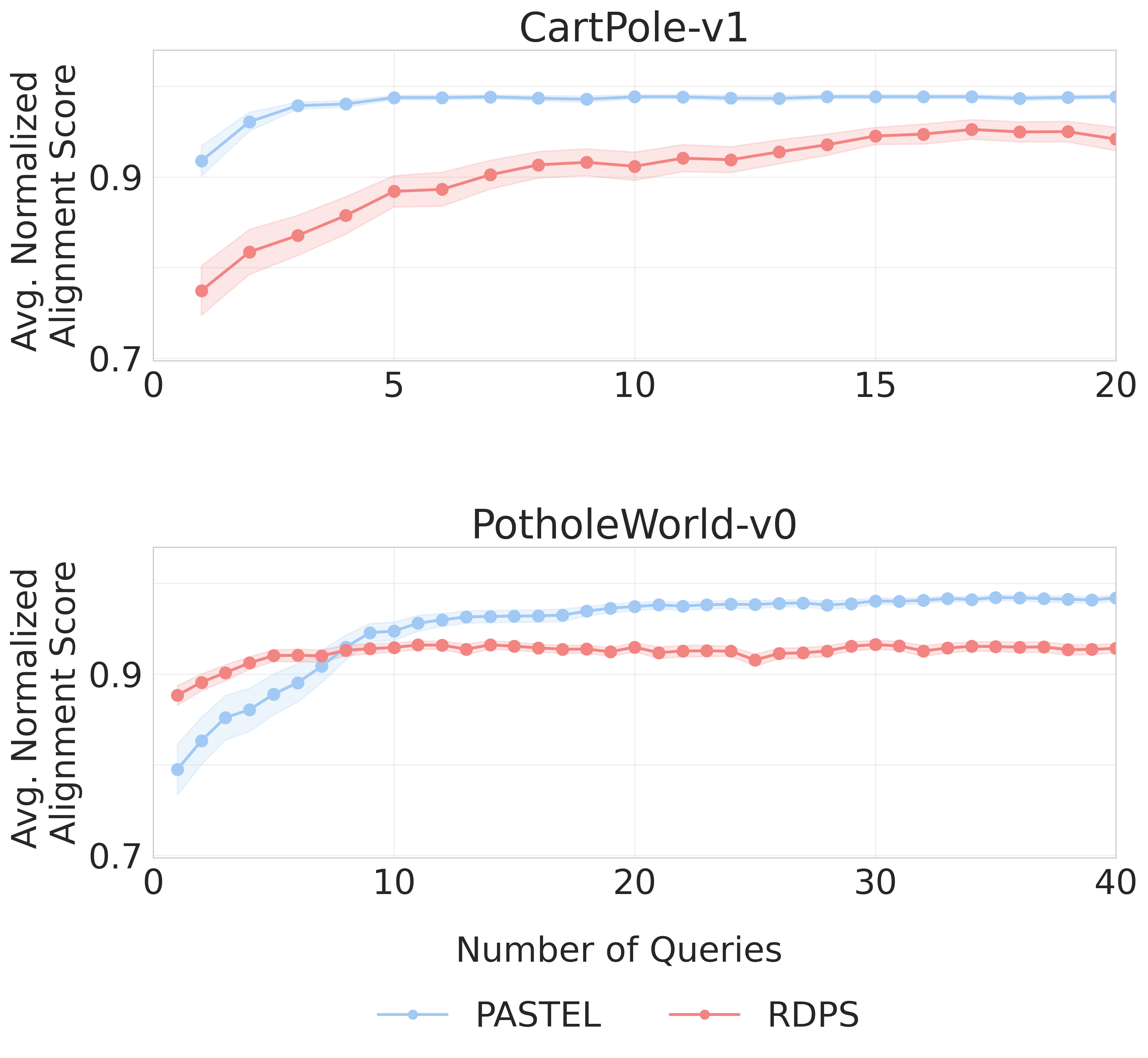}

    \caption{{Normalized alignment scores with varying $T$.} 
    Error bars correspond to standard error.
    Compared with the baseline, \interleavedalg{} more effectively utilizes a small number of human preference queries to produce more aligned interpretable policies.
    Interestingly, for PotholeWorld-v0, RDPS happens to choose strong initial guesses, but it struggles to improve the alignment of the policy with more queries.
}
\label{fig:sample_eff}
\end{figure}

\paragraph{\interleavedalg{} more efficiently produces better-aligned policies.} 
Because our goal is to not overburden a user, we aim to \textit{efficiently} output highly-aligned policies.
As a result, we evaluate the quality of the recommended policies with increasing $T$.
Specifically, in~\Cref{fig:sample_eff}, we plot the quality over number of queries, starting from $T=1$. 
\interleavedalg{} more rapidly outputs higher-quality policies. 
Interestingly, for PotholeWorld-v0, RDPS chooses strong initial guesses but struggles to improve with more queries. 
This result indicates that PASTEL can more effectively make use of the human feedback for policy selection and generation.

\begin{figure}[t]
    \centering
    \includegraphics[width=0.99\columnwidth]{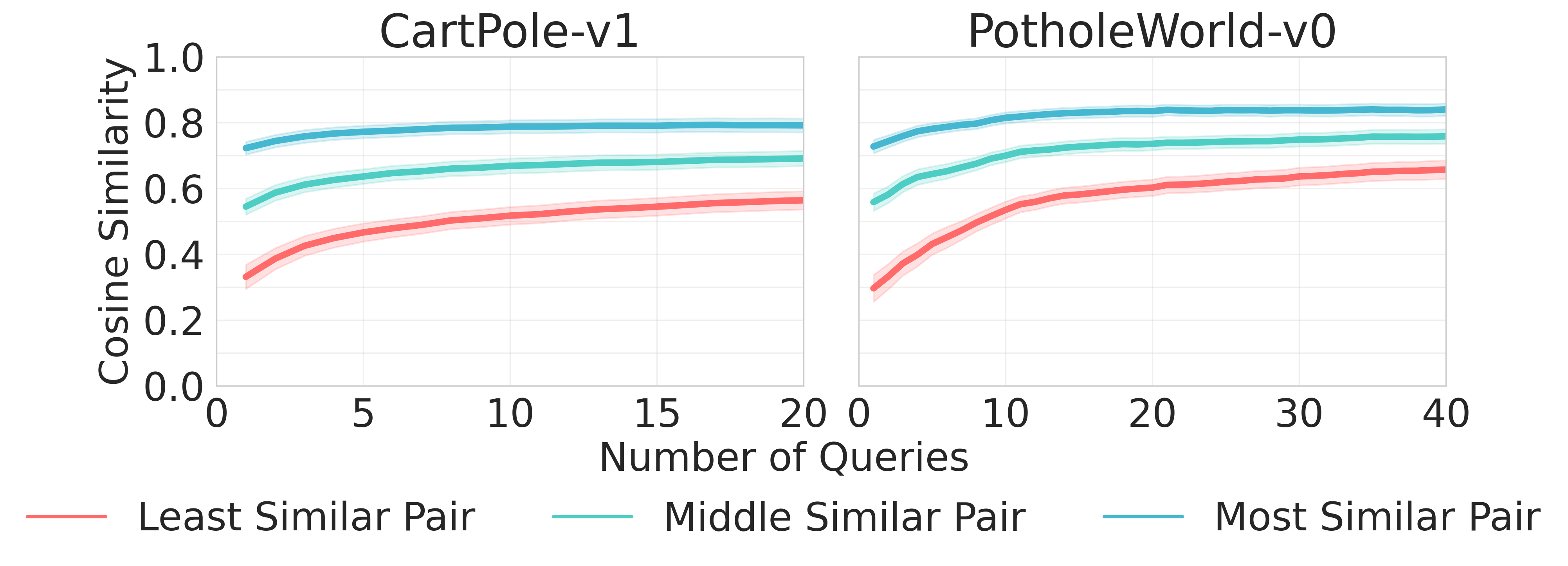}
    \caption{{Similarity of each  $\{\weight^i_t\}_{i=1}^N$ to the $\trueweight$.} We calculate the cosine similarity of the $N=3$ learned preference estimates in the ensemble for each environment. We do so by first ordering them in terms of least to most similar according to cosine similarity, then averaging over runs within each similarity bin (least, middle, and most similar). 
    This plot shows that, in both environments, \interleavedalg{} is indeed refining and improving its estimate of the true user preference.
    }
    \label{fig:cosine_similiarty}
\end{figure}

\paragraph{\interleavedalg{} generates more aligned policies because it iteratively refines its preference estimate.}  
We now seek to understand how \interleavedalg{} generates more aligned policies. 
We calculate the cosine similarity between the ground-truth preference vector $\theta$ and the ensemble members. 
Specifically, over successive preference queries, we first sort all members by the cosine similarity, then average along that axis across all runs and preference vectors. 
\Cref{fig:cosine_similiarty} shows that every curve climbs monotonically: a handful of early comparisons eliminate blatantly wrong weightings. %
After this rapid phase, the curves asymptote. 
This plateau is expected: once the algorithm learns a \emph{sufficient} direction to rank the set, additional queries may offer diminishing discriminative power. 

\begin{figure*}[th]
    \centering
    \begin{subfigure}
        \centering
        \includegraphics[width=0.60\textwidth]{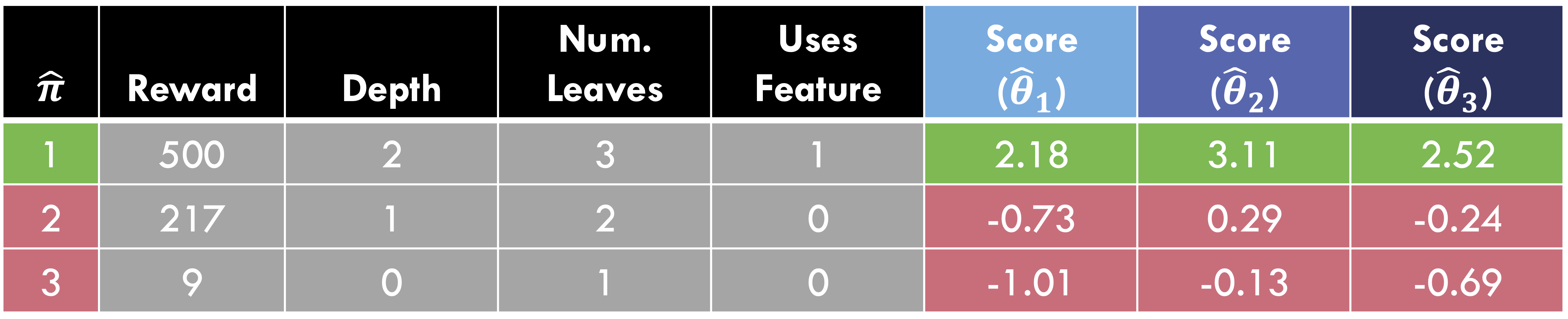}
    \end{subfigure}
    \begin{subfigure}
    \centering
        \includegraphics[width=0.65\textwidth]{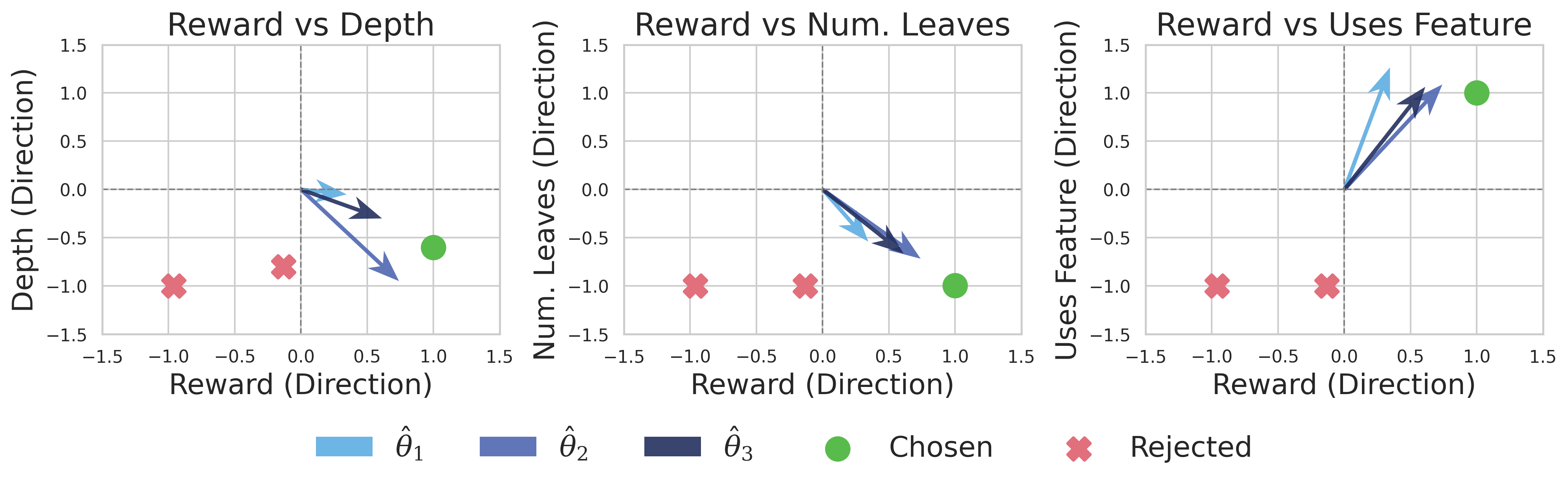}
    \end{subfigure}
     \centering
    \begin{subfigure}
        \centering
        \includegraphics[width=0.55\textwidth]{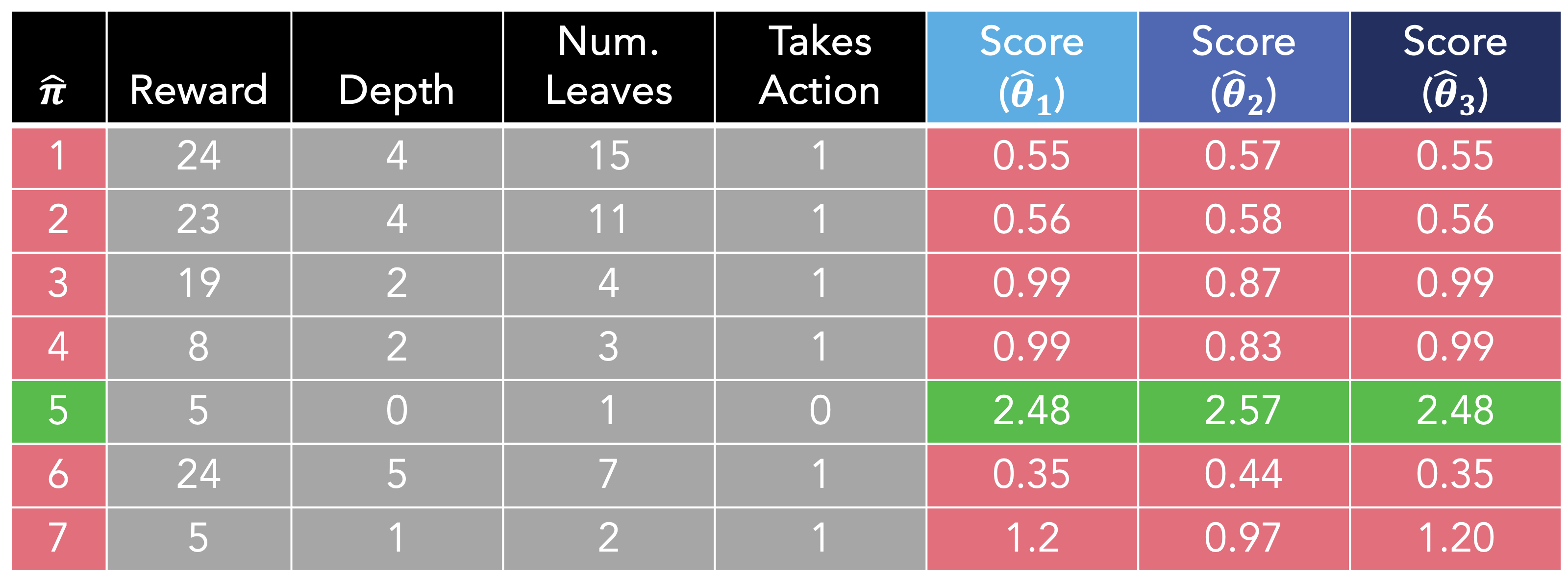}
    \end{subfigure}
    \begin{subfigure}
    \centering
        \includegraphics[width=0.6\textwidth]{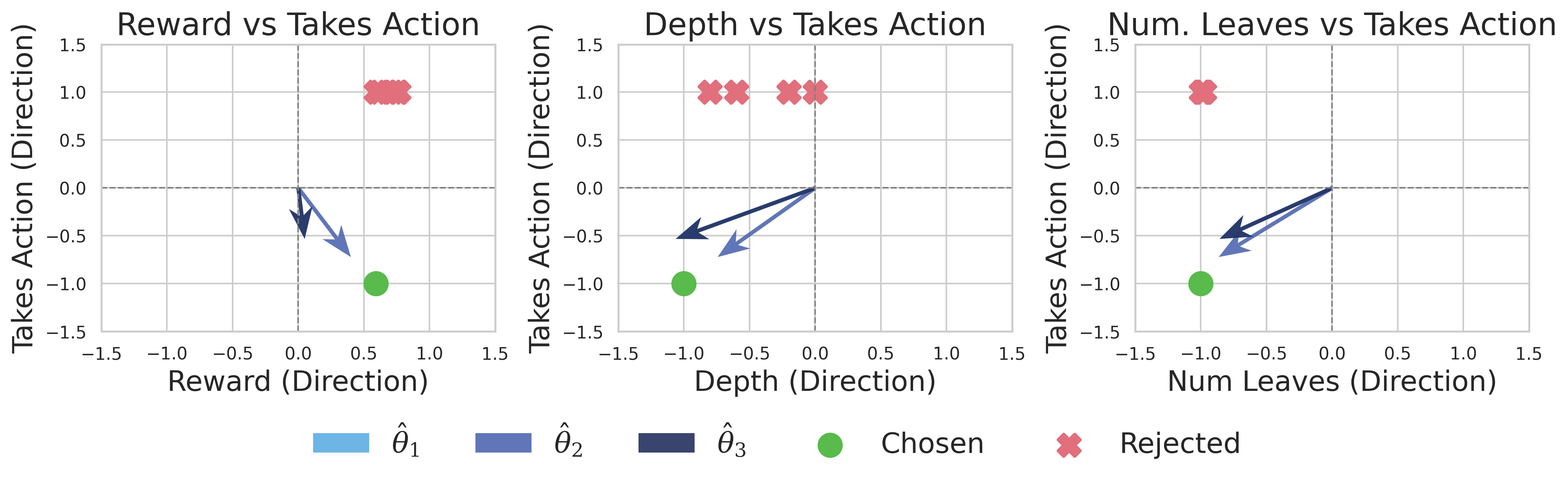}
    \end{subfigure}
    \caption{Example of how one can leverage and inspect the learned preferences and attributes from PASTEL in CartPole-v1 (top) and PotholeWorld-v0 (bottom). 
    For each environment and policy  $\hat{\pi}$ in the Pareto frontier, the top table shows the different values of the features (Reward, Depth, etc.) and the overall score according to each $\weight$.
    The overall ${{\hat{\pi}}}$ selected is in green and those not selected are in pink. 
    The three plots at the bottom show the directions of the $\weight$ for different feature comparisons. 
     }
    \label{fig:pref_radar}
\end{figure*}

\subsection{RQ 2: Human-AI Interaction}
\label{subsec:hai_interaction}
We now illustrate the benefits of a few of the modeling choices introduced by \interleavedalg. 
We first show the envisioned interactions that users could have with the entire system.
We then show how a few design choices contribute to the comprehensibility of the system.

\paragraph{Modeling the factors that contribute to preference alignment enables users to better understand preference tradeoffs. } 
One distinguishing factor of \interleavedalg{} is that we represent each policy as a compact subset of features in contrast to uninterpretable latent modeling approaches and approaches that bypass these factors to simply output a point estimate. 
For example, RDPS only outputs the current best policy, which does not enable the user to intuitively understand the contribution of each feature to the final policy.
We visualize how a user can interact with the learned preference models and policy features in~\Cref{fig:pref_radar}.
The tables show that the user can investigate which $\weight$ voted for each $\hat{\pi}$, in addition to the overall winner.
The line plots highlight that the user can decompose the assessment into pairwise comparisons over features to see the direction that the $\weight$s point in for each combination. 
The Pareto frontier filtering means that users would only have to inspect a small subset of alternatives, rather than hundreds or thousands.

\paragraph{Implementation details enable the system to potentially be used in real time.} 
Because we envision that this system could be used to elicit from downstream users, we prioritize efficiency in our approach.
As a result, each EA call only takes around $1 $ minute of wall clock time due to algorithmic details and parallelization.
Consequently, with well-spaced parallelized runs of the EA, each individual run could finish in less than $10$ minutes.
Although RDPS completes 1 run of $20$ queries in around $1$ minute, \interleavedalg{} requires around $5$ minutes but produces much more aligned policies.

\begin{figure}[t]
    \centering
    
    \includegraphics[width=0.92\columnwidth]{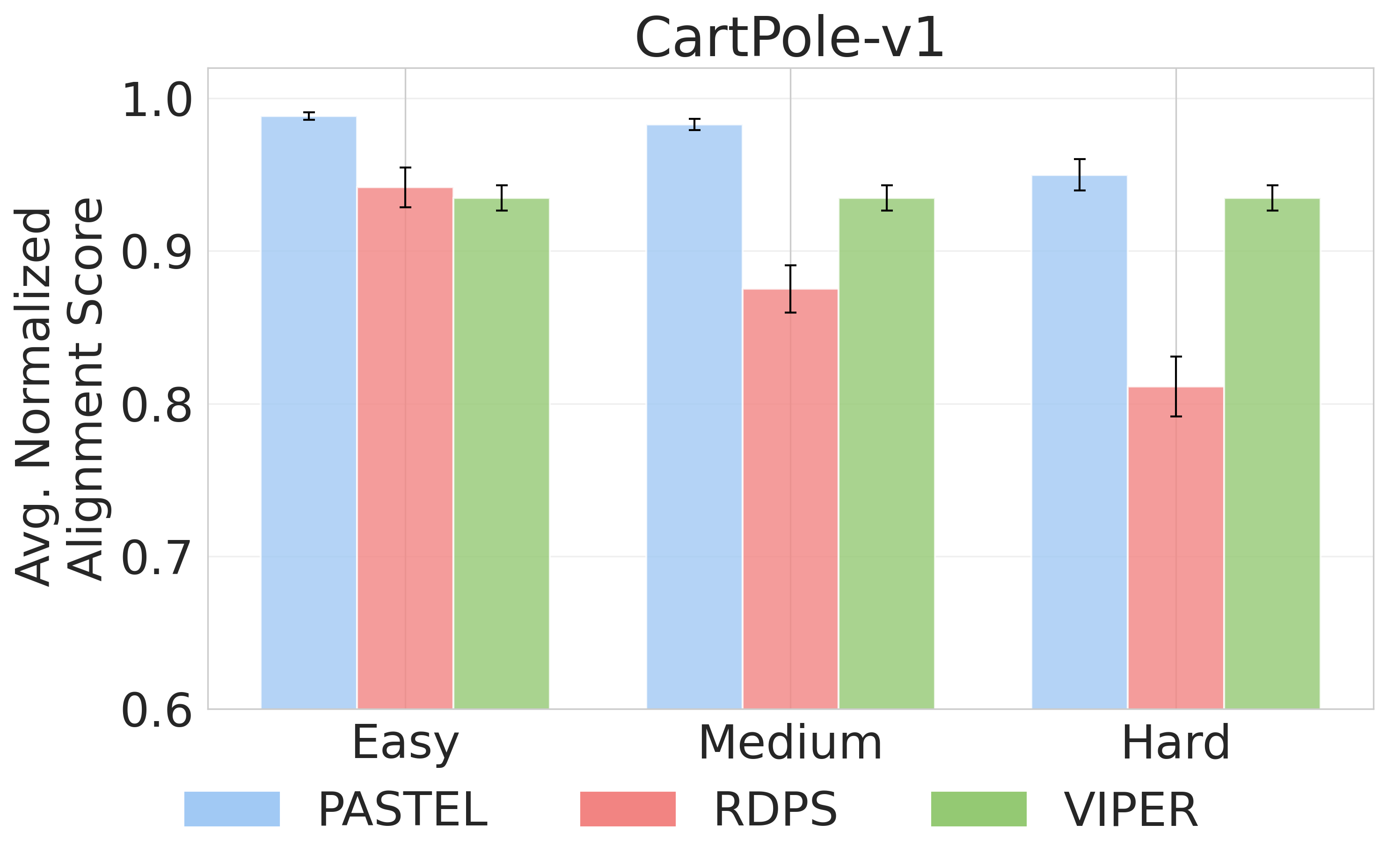}
    \caption{{\interleavedalg{} creates and finds better aligned policies than the baselines in all three noise regimes.}
    Error bars correspond to standard error. 
     \interleavedalg{} is more robust to preference noise than the baselines.
    }
    \label{fig:noise}
\end{figure}

\subsection{RQ 3: Robustness to Preference Noise}
We investigate whether \interleavedalg{} is robust to preference noise in CartPole-v0 for three different noise regimes: easy, medium, and hard.
We achieve these regimes by setting $\beta$ in~\Cref{eq:boltzmann_rational_pairwise} to values that result in progressively \textit{more} probabilistic disparity between the best and the worst policies in the original set. 
We set $\beta=10$, $\beta=30$, and $\beta=50$ for the easy, medium, and hard regimes, respectively.

\paragraph{\interleavedalg{} is more robust to preference noise.}
\Cref{fig:noise} shows that \interleavedalg{} finds better preference-aligned trees in all three noise regimes.
Note that VIPER does not learn preferences and therefore is resistant to noise (it will deterministically pick the reward-maximizing option).
Unsurprisingly, this resistance is beneficial in cases where more preference weight is placed on reward.
Compared to RDPS, \interleavedalg{} enjoys both higher preference alignment and lower variance.

\subsection{RQ 4: Ablation Study}
\Cref{tab:ablation} presents the results of our ablation study of the \interleavedalg{} algorithm. 
Overall, we find that different components of \interleavedalg{} have different, environment-dependent contributions to the overall performance.

\paragraph{Generating new policies most impacts the overall performance. }
We first discuss the effect of removing the EA component (\interleavedalg-DTEA). 
\interleavedalg-DTEA learns the underlying user preference by only querying from and recommending the policies in the initial set.
We find that, compared with \interleavedalg, \interleavedalg-DTEA results in a notable drop in performance---especially in CartPole-v1, where the score decreases from {$0.99 \pm 0.00$} to $0.89 \pm 0.02$. 
This result indicates that the additional ability to \textit{generate} new policies based on preference estimates most substantially impacts the ability to produce better-aligned policies. 

\begin{table}[t]
\centering
\begin{tabular}{lcc}
\toprule
\textbf{Algorithm} & \textbf{PotholeWorld-v0} & \textbf{CartPole-v1} \\ \hline
\interleavedalg{} & \num{0.9772} ± \num{0.0042} & \num{0.9865} ± \num{0.0028} \\
\interleavedalg-DTEA & \num{0.9349} ± \num{0.0043} & \num{0.8872} ± \num{0.0204} \\ 
\interleavedalg-ITER & \num{0.7158} ± \num{0.0470} & \num{0.9864} ± \num{0.0030} \\ 
\interleavedalg-PFF & \num{0.9668} ± \num{0.0054} & \num{0.9642} ± \num{0.0081} \\ 
\interleavedalg-CSS & \num{0.9707} ± \num{0.0052} & \num{0.9884} ± \num{0.0027} \\ 
\bottomrule
\end{tabular}
\caption{{Ablation study: average normalized alignment scores for all \interleavedalg{} ablations.} 
Error is standard error.
For PotholeWorld-v0, all components of \interleavedalg{} contribute to its performance. However, CartPole-v1 is simpler, so the major benefit stems from the EA to generate more aligned policies (\interleavedalg{} vs. \interleavedalg-DTEA). Overall, the algorithmic components of PASTEL contribute to its performance.}
\label{tab:ablation}
\end{table}

\paragraph{Interleaving preference learning and policy generation helps in some cases.}
The non-iterative variant (\interleavedalg-ITER) first exhausts the $\maxiter$ preference queries, then runs the EA.
In contrast, \interleavedalg{} interleaves preference learning and policy generation.
As a result, this ablation tests whether generating new policies throughout the algorithm is more useful than first learning the preferences and then using the preference estimate to guide the EA. 
\interleavedalg-ITER exhibits a significant performance degradation in PotholeWorld-v0;
in contrast, \interleavedalg-ITER maintains comparable performance in CartPole-v1.
In CartPole-v1, the initial VIPER–extracted tree set is already sufficient for learning a reasonable preference estimate, so expanding the set of candidate policies throughout the learning process is not necessary for extracting additional preference information.
However, in {PotholeWorld-v0}, the initial VIPER-extracted trees provide poor coverage of high-quality regions; without interleaving, the system spends its entire feedback budget comparing sub-optimal policies, so the eventual EA search is guided by a potentially lower-quality preference model.
By contrast, the alternating scheme continuously injects improved trees, steering both the preference model and subsequent evolutionary steps toward promising areas and yielding higher final utility.

\paragraph{Pareto frontier filtering provides modest benefit.}
We now discuss the impact of not filtering by the Pareto frontier (\interleavedalg-PFF).
Compared with \interleavedalg, \interleavedalg-PFF has a slight alignment reduction in both environments, indicating that filtering contributes modestly but consistently to overall performance. 
We note that some of the benefit of this filtering is not only performance but also in reducing the number of policies that the human would inspect (as discussed in~\Cref{subsec:hai_interaction}).

\paragraph{\interleavedalg{} is relatively robust to the choice of elicitation strategy. }
We now ablate the choice of elicitation strategy.
Specifically, we compare the designed preference elicitation strategy used by \interleavedalg{} with random sampling (\interleavedalg-CSS).
Interestingly, \interleavedalg-CSS leads to only a minor performance drop in both environments compared with \interleavedalg.
This robustness is particularly encouraging given that many preference elicitation methods employ a ``warm start" approach, beginning with random queries to broadly explore the preference space before transitioning to more targeted querying~\citep{saha2021optimal}. 
\interleavedalg{} could benefit from such hybrid approaches in future work.

\section{Discussion}
Although we study our approach with DT policies, our framework is general enough to accommodate policies of various forms and architectures~\citep{kenny2022towards,verma2018programmatically,ma2021learning,hein2018interpretable}. 
The key insight that interleaving preference elicitation with policy evaluation can improve alignment extends beyond any specific policy representation.
Through our design choices---including focusing on the pairwise comparison setting, query efficiency, and algorithm speed---we hope our approach could be used for real-world tasks where users must quickly converge on a policy. 

We also highlight how PASTEL could be incorporated into real-world domains. 
In medical imaging–based diagnosis, for example, a DT policy might branch on clinically relevant features (e.g., lesion size, texture), making its reasoning transparent to clinicians. Preferences could then encode properties valued by domain experts, such as shallow depth for ease of review, or the inclusion of high-value diagnostic features. In self-driving cars, a DT policy might branch on scene attributes (e.g., distance to nearest vehicle, pedestrian proximity) to determine driving actions. Human preferences could specify trade-offs over structural attributes, favoring trees that, for example, prioritize safety-related features early. In both cases, the ability to generate new candidate DTs during learning enables the system to explore novel combinations of features guided by these preferences.

\section{Related Work}
\label{sec:rel-work}

\paragraph{Interpretable Machine Learning.}
Interpretable machine learning (ML) has become increasingly important as AI agents are deployed for more complex and sensitive use cases~\citep{prashanth2016cumulative,chebotar2021actionable}. 
The need for interpretability arises from the desire to understand, appropriately trust, and effectively manage these systems. 
The most applicable line of work is interpretable RL. 
Although many structures have been proposed to use in lieu of neural networks for RL policies~\citep{verma2018programmatically,kenny2022towards},
we focus on DT policies due to the general consensus that they are human-understandable~\citep{lipton2018mythos,rudin2019stop}. 
However, their discrete structure is not immediately amenable to gradient-based training.
Previous work applied gradient-based training by introducing non-linearities in the splits~\citep{silva2020optimization}, but the conversion of the so-called soft tree~\citep{irsoy2012soft} to a standard DT results in severe performance loss, making it inapplicable in our setting.
Moreover, prior work trains DT policies only from the perspective of reward maximization~\citep{bastani2018verifiable,topin2021custard}.
Instead, we view reward-based metrics as one class of properties, so our method aligns policies with both reward and policy-wide interpretability metrics. 

\paragraph{Learning from Human Feedback.}
There is growing interest in the area of learning from human feedback~\citep{griffith2013policy,hadfield2016cooperative,stiennon2020learning} due to the difficulty of specifying concrete objectives that capture the full extent of desired behavior.
Early work collects preferences over agent trajectories to train a reward model $r_\theta$, and the resulting cumulative reward $R(\tau; \mathbf{\theta}) = \sum_t r_\theta(s_t, a_t)$ is used to model preference probabilities via the Bradley-Terry model~\citep{christiano2017deep}.
Similar techniques are used for language models, where preferences over two \textit{completions} $y_i, y_j$ of queries $x$ are used to train a reward model $R(x, y)$.
The language model is then fine-tuned using RL~\citep{ouyang2022training} with the reward model. 
In contrast, we estimate a utility function over interpretable policies using policy-level features, and use it to actively guide the generation of new policies that align with user preferences.
This utility function need not be decomposable into a sum over transition utilities.

\paragraph{Preference Elicitation.}
Preference elicitation and learning have been extensively studied across various disciplines~\citep{chajewska2000making,conen2001preference,loepp2014choice,weernink2014systematic,li2023eliciting}.
The objective of most work in this area is to determine a full or partial ranking over alternatives by employing methods such as pairwise comparisons~\citep{eric2007active,lu2011robust,branke2017efficient} or asking individuals to rank their top choices among all or a subset of alternatives \citep{lu2011vote,soufiani2013preference,drummond2014preference,zhao2018cost}. 
Our work builds on these works, but it shifts the focus from eliciting rankings to learning the underlying preference model parameters to aid in \textit{generating} preference-aligned interpretable policies. 
Our approach shares similarities with Bayesian Experimental Design \citep{chaloner1995bayesian,rainforth2024modern}, where the objective is to learn information about the underlying user preference. 
However, we integrate preference elicitation and learning with an emphasis on aligning models with the preferences of downstream users.

\section{Limitations and Future Work}
\label{sec:limits}
One limitation of our work is the assumption of static and linear user preferences. 
Although these are common assumptions, future work could explore techniques for modeling and adapting to evolving user preferences over time~\citep{kahneman2013prospect}. 
Furthermore, interpretability is inherently subjective; it can vary significantly depending on the user's background, experiences, and domain knowledge~\citep{zhou2021evaluating}.
Although we aim to capture \textit{task-specific} factors that influence a user's judgment of a policy, future work could incorporate \textit{user-specific} factors.

Another limitation is the use of synthetic data, which may not capture the diversity of real-world user perspectives. 
In future studies, incorporating a wider range of user input and adopting an \textit{application-grounded} evaluation approach~\citep{doshi2017towards} could provide additional insights by leveraging real-world data to model the latent factors that influence user preferences. 
Involving end users would also help determine the best user interface and presentation of such policies before deployment.

\section{Conclusion}
\label{sec:conclusion}
We proposed to incorporate user feedback directly into the interpretable policy generation process. 
Through experiments in two environments, we demonstrated that our method not only produces DT policies that are better aligned with the underlying preferences but also does so efficiently, in 40 queries or fewer. 
Our work lays the groundwork for future research on developing more user-centered, interpretable RL agents that prioritize human alignment.

\section*{Acknowledgments}
This work was supported in part by NSF grant IIS-2046640 (CAREER).

\label{appx:addtl_results}

\section*{Ethical Statement}

Though interpretable ML tools can provide insight into system behavior, they can also give a user the false impression of understanding.
Likewise, a user may place more trust in a system simply because it is labeled ``interpretable,'' even without interacting with the available oversight functionality.
We ensure the user participates in our system by explicitly posing queries to them, and we emphasize the need to integrate our approach into a broader system.
Relatedly, when asking a user for preferences, the system may fail: the user may misunderstand their role, the preference model may poorly represent the user's preferences, or the preferences may not be satisfied by the returned result.
Toward mitigating these concerns, we take the following actions.
First, we use a simple query form: ``Which of these two options do you prefer?''.
Here, we aim to make the system as easy as possible for end users to interact with, while also enabling them maximal flexibility in providing pairwise feedback. 
Second, we directly expose learned preferences in a concise format (one scalar weight per property) so a user can evaluate whether their preferences were captured.
Third, our system evaluates the final result using these preferences, showing which properties are present and to which degree.

This work did not involve any human subjects or data about users. All of the preference data is synthetic.
We rely on synthetic user feedback both for ease of experimentation and due to ethical considerations.
In particular, there is growing concern regarding researchers conducting user studies for their own sake, leading to end users being overburdened without clear benefit to the research goal. 
Because our work seeks to understand how one could integrate preferences into the generation of interpretable policies, relying on well-studied assumptions in the literature for the preference elicitation component, we opt not to engage with real users for the purpose of this work.
We believe Responsible AI Development (RAI) includes responsibly \textit{choosing} when it is appropriate to involve end users.

\newpage
\bibliography{main}

\end{document}